\documentclass[10pt,twocolumn,letterpaper]{article}

\usepackage{wacv}              

\usepackage[accsupp]{axessibility}
\usepackage{graphicx}
\usepackage{amsmath}
\usepackage{amssymb}
\usepackage{booktabs}
\usepackage{algorithm}
\usepackage{algpseudocode}
\usepackage{xcolor}
\usepackage[table]{xcolor}
\usepackage[pagebackref,breaklinks,colorlinks]{hyperref}
\usepackage{tabularx}
\usepackage{multirow}
\usepackage{makecell}
\usepackage{colortbl}
\usepackage{svg}
\usepackage[capitalize]{cleveref}

\newcommand{\LSP}{\textsc{LSP}}
\definecolor{posgreen}{rgb}{0.0, 0.5, 0.0}
\definecolor{oursgray}{gray}{0.92}

\crefname{section}{Sec.}{Secs.}
\Crefname{section}{Section}{Sections}
\Crefname{table}{Table}{Tables}
\crefname{table}{Tab.}{Tabs.}
\crefname{algorithm}{Alg.}{Algs.}
\Crefname{algorithm}{Algorithm}{Algorithms}

\def\wacvPaperID{3775} 
\def\confName{WACV}
\def\confYear{2027}

\begin{document}

\title{ANCHOR: Adaptive Non-parametric Continual Hyperspherical\\
Open-set Recognition for Home-Robot Object Recognition}

\author{
    Rishav Kumar \quad Darshita Jain \quad Anima Majumder \\
    TCS Research, Bengaluru \\
    {\tt\small \{rishav.k9, darshita.jain, anima.majumder\}@tcs.com}
}

\maketitle

\begin{abstract}
Continual open-set domain adaptation requires a system to adapt across a domain shift, reject unknown objects, and learn new classes without forgetting. The standard approach of aligning target features to the source pulls unknown objects into the known region and compromises the open-set boundary; updating the network online further causes catastrophic forgetting of earlier classes. On the COSDA-HR benchmark, even a carefully tuned gradient-trained pipeline reaches only $17\%$ known-class accuracy once $90\%$ of unknowns must be rejected. We propose ANCHOR to resolve both conflicts without updating the network: on a frozen backbone, it decouples classification and open-set rejection into separate feature spaces, classifying in a domain-aligned space to bridge the domain gap while scoring rejection in the raw feature space so the source-calibrated boundary is never corrupted by alignment. Evaluated on COSDA-HR with a DINOv2-B backbone, ANCHOR reaches an H-Score of $63.58$, outperforming all baselines, and is the only method to achieve positive backward transfer, doing so across both self-supervised transformer and supervised CNN backbones. On a constructed CORe50 protocol it again leads on H-Score, with positive backward transfer on the same backbone. The framework requires no backpropagation on the target stream.
\vspace{-5pt}
\end{abstract}

\section{Introduction}
\label{sec:intro}
A defining challenge in embodied vision is cross-domain object recognition. For instance, consider a user who introduces a novel object such as a handheld mug and expects the robot to subsequently locate it amidst the heavy clutter of a natural environment. To answer, the robot must bridge a domain gap between the clean handheld demonstration and the cluttered scene (Domain Adaptation \cite{li2026clip}), ignore the many unfamiliar background objects in the scene (Open-Set Recognition \cite{geng2020recent}), and incrementally learn new objects without forgetting earlier ones (Continual Learning \cite{de2021continual}). Kishida et al.~\cite{kishida2021object} demonstrate that solving each task in isolation does not suffice, because the standard optimization strategies for these problems inherently conflict. They formalize this joint challenge through the Continual Open Set Domain Adaptation for Home Robot (COSDA-HR) benchmark.

This conflict manifests as a severe empirical bottleneck. On COSDA-HR, a careful combination of state-of-the-art domain adaptation, open-set, and continual-learning methods reaches only about $17\%$ known-class accuracy once the system is required to reject at least $90\%$ of unknown objects \cite{kishida2021object}. Two mechanisms explain why a strong pipeline still degrades. First, the standard remedy for domain shift is to align target features toward the source. The same alignment also pulls unknown objects into the known region, degrading the open-set boundary the rejector depends on, so alignment and rejection work against each other. Second, gradient-based test-time adaptation \cite{wang2020tent, liang2020shot} updates network parameters on an unlabeled, non-stationary stream, causing representational drift that accumulates across episodes and produces catastrophic forgetting of earlier classes \cite{kirkpatrick2017overcoming}. 

To resolve these conflicting objectives, we propose an alternative approach. Rather than updating the feature extractor, we freeze a self-supervised backbone (DINOv2 \cite{oquab2023dinov2}) that natively maps images to a well-structured unit hypersphere, and we adapt only the geometry of the class prototypes. This design choice allows us to decouple two operations that the joint setting otherwise forces into conflict. Classification is explicitly routed through a domain-aligned view of the features, where bridging the domain gap improves accuracy. Conversely, open-set rejection is scored in the original feature space, where the source-calibrated boundary remains structurally valid because alignment never corrupts the unknown distribution. We title the resulting system ANCHOR (Adaptive Non-parametric Continual Hyperspherical Open-set Recognition). On Kishida et al.'s original ResNet-18 backbone, ANCHOR raises known-class accuracy at the strict operating point from $17\%$ to $24.5\%$. Because the backbone is unchanged, this gain comes from the prototype geometry alone. A frozen DINOv2-B backbone raises it further, to $44.98\%$.

ANCHOR operates in two stages. Offline, as source classes arrive episode by episode, it constructs a prototype bank via spherical averaging and calibrates a strict rejection threshold from known-class statistics. At deployment, it processes the unlabeled target stream through two explicitly decoupled representational pathways. The inference pathway classifies in the aligned space and rejects in the raw space, using a threshold that scales with measured prototype drift. The adaptation pathway admits only high-confidence target features past a source-calibrated admission gate, stores them in a bounded per-class buffer, and folds them into the prototype using a closed-form von Mises-Fisher update \cite{banerjee2005clustering} that maintains proximity to the original source direction. This anchoring mechanism prevents unbounded prototype drift, so that even under severe distribution shift the earlier-class prototypes stay stable. A class centroid can shift toward its target distribution but stays bounded by the required confidence threshold.

Our primary contributions are as follows:
\begin{enumerate}
\item \textbf{A decoupled architecture for alignment and rejection.} ANCHOR performs classification in an aligned feature space and open-set rejection in the raw feature space. This prevents domain alignment from shifting the established rejection boundary. We empirically show that coupling these spaces reduces open-set accuracy, a common failure of standard approaches (\cref{tab:ablation}).
\item \textbf{Drift-scaled thresholding and anchored prototype updates.} We introduce a rejection threshold dynamically scaled by measured prototype drift, paired with an anchored von Mises-Fisher update behind an admission gate. This lets prototypes track the target domain while keeping drift on earlier classes bounded.
\item \textbf{Empirical validation on two benchmarks.} ANCHOR is the only method in our study that improves known-class accuracy and preserves earlier classes at once, at the strict open-set operating point and with no target-domain backpropagation. This holds on COSDA-HR across both self-supervised transformer and supervised CNN backbones, and again on a constructed CORe50 protocol, where competing methods forget heavily (\cref{tab:comparison,tab:core50}).
\end{enumerate}

\section{Related Work}
\label{sec:related}

\subsection{Continual Learning and Foundation Models}

Classical continual learning addresses catastrophic forgetting through regularization (EWC~\cite{kirkpatrick2017overcoming}, LwF~\cite{li2017learning}), architectural expansion (DER~\cite{yan2017der}), or memory replay (iCaRL~\cite{rebuffi2017icarl}, BiC~\cite{wu2019large}). With frozen pre-trained ViTs, prompt-based methods such as L2P~\cite{wang2022learning} and DualPrompt~\cite{wang2022dualprompt} steer the model sequentially, but they assume a static target distribution. Training-free methods including FeCAM~\cite{goswami2023fecam}, SLCA~\cite{slca}, RanPAC~\cite{mcdonnell2023ranpac}, and SimpleCIL~\cite{zhou2024simplecil} show that nearest-class-mean (NCM)~\cite{mensink2013ncm}, random-projection, or Mahalanobis classifiers on frozen features can match or exceed gradient-trained continual learning; recent analysis even reports frozen-feature prototypes approaching the joint-training upper bound without any learnable parameters~\cite{momeni2025achieving}. These results corroborate our central premise that the backbone need not be updated. ANCHOR works in this training-free family but extends it to the harder setting where domain shift and unknown objects are present throughout the episode stream, which none of the above address. In our COSDA-HR experiments it is the only training-free method we evaluated that keeps backward transfer non-negative while unknowns are streamed (\cref{tab:comparison}).

\subsection{Domain Adaptation and Test-Time Adaptation}
Unsupervised domain adaptation reduces feature divergence through adversarial alignment (DANN~\cite{ganin2016domain}, CDAN~\cite{long2018conditional}) or second-order statistics matching (CORAL~\cite{sun2016return}). Test-time adaptation methods such as TENT~\cite{wang2020tent}, SHOT~\cite{liang2020shot}, and CoTTA~\cite{wang2022continual} update parameters on unlabeled target streams. We observe that in the continual open-set setting, gradient-based test-time adaptation accumulates drift and weakens the rejection boundary over episodes: in our comparison (\cref{tab:comparison}) SHOT-IM reaches moderate closed-set accuracy but negative backward transfer, and OVANet~\cite{saito2021ovanetonevsallnetworkuniversal} yields low H-Score under open-set confusion. ANCHOR instead operates in closed form on second-order statistics of the unlabeled target pool, which avoids parameter drift.

\subsection{Open-Set Recognition}
Open-set recognition bounds the known feature space to reject semantic outliers, using extreme value theory (OpenMax~\cite{bendale2016towards}), energy scores~\cite{liu2020energy}, or distance thresholds~\cite{yoshihashi2019classification}. Domain adaptation and open-set recognition are directly at odds: feature alignment pulls target features, unknowns included, toward the source manifold, degrading the very boundary the rejector depends on. Concurrent work shows that source-free open-set DA on frozen vision-language models can avoid retraining the backbone~\cite{li2025vlmopenxpert}; ANCHOR shares this training-free stance but, in the harder continual setting, scores classification in the aligned space and rejection in the raw space. To our knowledge this decoupling has not been applied to continual open-set domain adaptation, and we verify that it is what keeps alignment from degrading rejection.

\begin{figure*}[t]
\centering
\includegraphics[width=\linewidth]{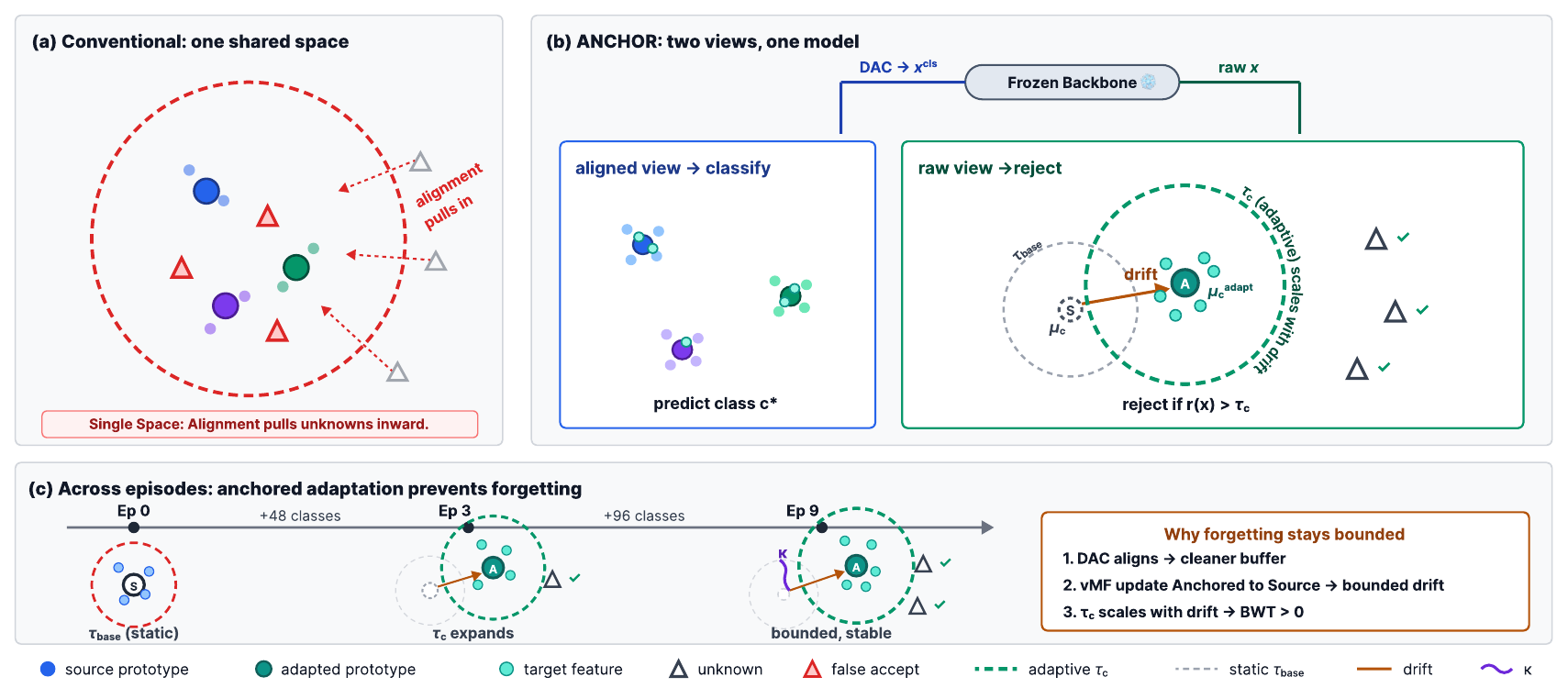}
\caption{\textbf{The ANCHOR Decoupling Principle.} 
\textbf{(a) Conventional:} Shared spaces for classification and rejection cause domain alignment to pull unknown objects ($\Delta$) into the known region, leading to false accepts. 
\textbf{(b) ANCHOR:} Tasks are decoupled. Classification uses a domain-aligned view ($x^{\mathrm{cls}}$) and predicts true class $c^*$, while rejection scores raw features so the source-calibrated boundary ($\tau_{\mathrm{base}}$) is never corrupted by alignment.
\textbf{(c) Stable Adaptation:} Prototypes adapt via a $\kappa$-anchored vMF update, so drift stays bounded; the rejection threshold ($\tau_c$) scales with that drift, which is what keeps backward transfer non-negative.}
\label{fig:method}
\end{figure*}

\subsection{Continual Open-Set Domain Adaptation}
The COSDA setting was formalized by Kishida et al.~\cite{kishida2021object}, who paired a dual-branch adversarial network with BiC~\cite{wu2019large} bias correction. More recent source-free open-set methods refine target-private clusters with uncertainty-guided pseudo-labels~\cite{litrico2026uncertainty}, but they remain non-continual and gradient-based, and so incur the parameter drift that our closed-form updates avoid. In our reproduction, gradient reversal and parametric updates forget heavily over the ten episodes and weaken the open-set boundary. ANCHOR makes no gradient updates on the target stream, and unlike these baselines it keeps backward transfer non-negative while reaching a competitive H-Score.

\section{Method}
\label{sec:method}

\noindent\textbf{Notation and setup.}
A frozen backbone $\phi$ maps an image to a unit-norm feature $x\in\mathbb{S}^{d-1}$, where $d$ is the backbone's embedding dimension ($d{=}768$ for DINOv2-ViT-B). We write $x$ for the raw backbone output and $x^{\mathrm{cls}}$ for the domain-aligned feature. Classification always uses $x^{\mathrm{cls}}$; open-set rejection always uses $x$. This split is the core of the method (\cref{fig:method}), and we return to it in \cref{sec:dac}.

Episodes $e=0\ldots9$ each introduce $16$ new classes. At episode $e$ the model has seen $16(e{+}1)$ classes and must classify them, reject unknowns, and retain earlier classes. The backbone $\phi$ is never updated. All adaptation, meaning the prototype update, the alignment transform, and the rejection threshold, is strictly causal and proceeds episode by episode (\cref{alg:anchor} summarizes one episode step). The alignment statistics are estimated once per episode from the unlabeled target pool (transductive, label-free), as is standard in unsupervised domain adaptation. We use this transductive estimate rather than an online streaming alternative, which costs H-Score and can turn backward transfer negative (numbers in supp.\ Sec.~F).

\subsection{Hyperspherical Prototypes and Rejection}
\label{sec:proto}

A unit prototype $\mu_c$ is the L2-normalized mean of all source features for class $c$:
\[
\mu_c = \mathrm{norm}\!\left(\frac{1}{|S_c|}\sum_{x\in S_c}x\right),
\]
where $S_c$ is the set of source training samples for class $c$ and
$\mathrm{norm}(\cdot)$ denotes L2 normalization onto the unit sphere.

A test feature is classified by maximum cosine similarity to the prototypes, and rejected as unknown when its distance to the predicted prototype exceeds a per-class threshold. The base threshold is calibrated on source statistics:
\begin{equation}
\tau_{\mathrm{base}} = \mathcal{P}_{q}\!\big(\{1-\langle x,\mu_{c(x)}\rangle\}_{x\in\mathrm{src}}\big),
\label{eq:taubase}
\end{equation}
where $\mathcal{P}_q$ is the $q$-th percentile of source own-class cosine distances, initialized at $q{=}99.8$ so the threshold admits all but the most distant $0.2\%$ of source samples: loose enough to retain known classes, yet tight enough to bound the known region. Under domain shift, known target features drift away from their source prototypes, so a static, source-calibrated threshold over-rejects them. \Cref{sec:aosd} makes it drift-aware and sets $q$ automatically per episode.

\subsection{Domain-Aligned Classification (DAC)}
\label{sec:dac}

Target features are covariate-shifted from the source in two ways. The first-order mean offset is handled at two scales: DAC re-centers the global source--target offset, while the prototype update (\cref{sec:vmf}) tracks the residual per-class drift. The second-order reshaping is more damaging: variable lighting, viewpoint, and clutter turn compact source clusters into elongated, rotated ones in the target domain, and matching means alone leaves this misaligned covariance geometry in place.

The aligned space improves classification, but routing it to the rejector removes detection of unknowns: the alignment transform pulls unknown features into the known manifold and erases the source-calibrated boundary. We verify this in \cref{tab:ablation}, where the coupled variant loses more than $30$ percentage points of unknown-object accuracy. Rejection therefore always uses raw $x$.

Concretely, let $P\in\mathbb{R}^{d\times k}$ be the top-$k$ PCA basis of the source features ($k{=}128$; H-Score is stable across $k\in[64,192]$, supp.\ Sec.~E.1), and let
$\Sigma_s,\Sigma_t\in\mathbb{R}^{k\times k}$ be the shrinkage-regularized
source and target covariances in that subspace. Throughout, a feature $x$ is treated as a $d$-dimensional column vector and $T$, $P$ act on it by left-multiplication; our implementation stores features as row-batched tensors and applies the algebraically identical transpose form, $XA^{\top}$ for a batch $X$, so no convention flip is involved. The CORAL~\cite{sun2016return} transform that maps the target covariance onto the source is
\begin{equation}
T=\Sigma_s^{1/2}\Sigma_t^{-1/2}.
\label{eq:T}
\end{equation}

DAC removes the source--target mean offset by re-centering and applies $T$ inside the top-$k$ subspace, since the domain shift is concentrated there, leaving the orthogonal complement, which carries open-set signal, untouched:
\begin{equation}
x^{\mathrm{cls}} = \Pi_{\mathbb{S}}\Big(P T P^{\top}(x-\mu_t) + (I-PP^{\top})(x-\mu_t) + \mu_s\Big),
\label{eq:dac}
\end{equation}
where $\mu_s$ and $\mu_t$ denote the raw global centroids (unnormalized arithmetic means) of the source dataset and the current unlabeled target pool, respectively, and $\Pi_{\mathbb{S}}(\cdot)$ denotes $L_2$ projection onto the unit hypersphere $\mathbb{S}^{d-1}$. DAC is training-free and deterministic, requiring one closed-form matrix square root per episode.

\subsection{ Anchored Prototype Update (vMF)}
\label{sec:vmf}

For each known class we keep a FIFO buffer of the $M{=}30$ most recent target features that passed the source-calibrated admission gate (features within the
$\mathcal{P}_{90}$ source cosine distance, which keeps unknowns out; ablated in supp.\ Sec.~E.7). A von Mises-Fisher conjugate update~\cite{banerjee2005clustering} blends the source and target prototype directions in proportion to accumulated evidence:
\begin{equation}
\mu_c^{\mathrm{adapt}}=\mathrm{norm}\!\big(\kappa\,\mu_c+n_c\,\bar{x}_c^{\mathrm{tgt}}\big),
\label{eq:vmf}
\end{equation}

where $n_c$ is the number of admitted target features for class $c$ and $\kappa$ is the concentration of the vMF prior. $\kappa$ controls the stability–plasticity trade-off: a large $\kappa$ holds the prototype near its source direction (stability, less forgetting), while a smaller $\kappa$ lets accumulated target evidence pull it toward the target (plasticity, faster adaptation). Because the buffer caps $n_c$ at $M{=}30$ while $\kappa{=}100$, the adapted prototype draws at most a fraction $\rho{=}M/(\kappa{+}M){\approx}0.23$ from target data, so the source direction dominates and the prototype tracks the target without detaching from it. We fix $\kappa{=}100$ across all datasets and backbones; both parameters act only through $\rho$, and sweeps in supp.\ Sec.~E.5 show performance is robust to this choice.


\subsection{Adaptive Open-Set Detection (AOSD)}
\label{sec:aosd}

The source-calibrated threshold (\cref{eq:taubase}) assumes a stationary domain. Under continual shift, drift accumulates, and a rejector anchored to the frozen source prototype increasingly misrejects known objects that have moved toward the target distribution, which produces negative backward transfer. AOSD removes the stationarity assumption with two coupled adjustments.

\noindent\textbf{Prototype-adapted scoring.} The rejection score $r_c(x)$ is
measured against the adapted prototype $\mu_c^{\mathrm{adapt}}$ (\cref{eq:vmf})
rather than the frozen source prototype. The feature space stays raw; only the
reference point moves:
\begin{equation}
r_c(x)=1-\langle x,\;\mu_c^{\mathrm{adapt}}\rangle.
\label{eq:aosd_dist}
\end{equation}

\noindent\textbf{Drift-scaled threshold.} The amount a class has moved is itself a signal: a class whose prototype has drifted far toward the target domain has features that now sit farther from the source mean, so its boundary should open in proportion. We quantify this drift as $\mathrm{drift}_c = 1-\langle\mu_c,\,\mu_c^{\mathrm{adapt}}\rangle$, the cosine distance between the source and adapted prototypes, and scale the threshold up with it:

\begin{equation}
\tau_c = \tau_{\mathrm{base}}\,\big(1+\alpha\cdot\mathrm{drift}_c\big),
\qquad \alpha=2.0.
\label{eq:aosd_tau}
\end{equation}
Here, $\alpha$ controls threshold relaxation under drift (ablated in supp.\ Sec.~E.6). A class that has not drifted ($\mathrm{drift}_c{\approx}0$) keeps the source-calibrated boundary $\tau_{\mathrm{base}}$. A class that has drifted gets a wider boundary, which keeps its now-shifted known features inside instead of rejecting them, and this is what removes the negative backward transfer of the static threshold. The direction matters: subtracting drift (tightening the boundary as a class moves) is the intuitive but counterproductive choice, since drifted known features are \emph{farther} from the source mean and a tighter boundary rejects more of them; we confirm this in \cref{tab:ablation}. Because $\mu_c^{\mathrm{adapt}}$ comes from the anchored vMF update, $\mathrm{drift}_c$ stays bounded, so the boundary widens but remains bounded.

\noindent\textbf{Label-free percentile calibration (Otsu).} Rather than hand-fixing the base percentile $q$ in \cref{eq:taubase} per dataset, we set it automatically from the unlabeled target score distribution using Otsu's thresholding method~\cite{otsu1979threshold} (calibration details in supp.\ Sec.~E.8).

These two pathways form a mutually beneficial feedback loop. Improved alignment via DAC ensures that high-quality, task-relevant features pass the admission gate. This purified buffer produces a highly stable adapted prototype $\mu_c^{\mathrm{adapt}}$ and a precise drift estimate, establishing a calibrated boundary that reliably rejects outliers. As shown in \cref{tab:ablation}, neither component achieves this synergy in isolation.


\subsection{Classifier Variants}
\label{sec:classifiers}

We evaluate two heads. Both follow the decoupling fixed in
\cref{sec:method}: they classify on $x^{\mathrm{cls}}$ and reject on $x$.

\noindent\textbf{Local Subspace Prototypes (\LSP{}, training-free).}
Each class is represented by a single prototype centroid $\mu_i$ ($K{=}1$; raising $K$ gains under a point at the cost of a seed-dependent $k$-means step, so we keep the head deterministic, full grid in supp.\ Sec.~E.2) together with a small $p$-dimensional subspace $V_i$ ($p{=}2$), the top-$p$ principal directions of that cluster's source features. A test feature is
scored by the cosine similarity to its projection onto this local
subspace rather than to a bare centroid, which is what separates \LSP{} from
nearest-class-mean; at $p{=}0$ it recovers plain nearest-class-mean, isolating the subspace's contribution (supp.\ Sec.~E.2). The subspace absorbs the dominant within-class nuisance
variation (chiefly viewpoint and lighting), so a known object seen from a new angle still scores high instead of being pushed away from a single mean, helping most on deformable or texture-uniform categories such as scissors, dish, and plastic bottle (supp.\ Sec.~I). \LSP{} needs no labeled target data and no training.

\noindent\textbf{Hyperspherical Angular Margin Refinement (HAMR, source-trained).}
Fine-grained separation under domain shift benefits from a parametric head, but
a linear classifier trained on the non-stationary target stream collapses the
open-set boundary. HAMR avoids this by training a linear head \emph{offline
on source class labels only}, with the backbone $\phi$ frozen, on the
unit hypersphere $\mathbb{S}^{d-1}$, using an ArcFace-style~\cite{deng2019arcface}
angular-margin loss that separates multi-modal class distributions, tightening
the angular sub-clusters that distinct viewpoints of an object form (for
example, oblique views of a mug). It adds up to $10$ points on confusable
known classes at negligible cost, with no target-domain parameter updates.

\begin{algorithm}[h]
\footnotesize
\setlength{\abovedisplayskip}{2pt}\setlength{\belowdisplayskip}{2pt}
\caption{ANCHOR: episode step $e$}
\label{alg:anchor}
\begin{algorithmic}[1]
\State \textbf{Add prototypes} for the $16$ new classes; recompute
       $\tau_{\mathrm{base}}$ (\cref{eq:taubase}) over episodes $0\ldots e$.
\State \textbf{DAC:} PCA basis $P$ ($k{=}128$), shrinkage covariances
       $\Sigma_s,\Sigma_t$, transform $T$ (\cref{eq:T}).
\State \textbf{Align} classification features to $x^{\mathrm{cls}}$
       (\cref{eq:dac}); rejection keeps raw $x$.
\State \textbf{Update prototypes} via vMF from the buffers, giving
       $\mu_c^{\mathrm{adapt}}$ (\cref{eq:vmf}).
\State \textbf{Compute drift-scaled thresholds} $\tau_c$ (\cref{eq:aosd_tau}).
\State \textbf{Classify} on $x^{\mathrm{cls}}$ (\LSP{} projection or HAMR logit) $\to c^\star$.
\State \textbf{Reject} as unknown if $r_{c^\star}(x)>\tau_{c^\star}$ (\cref{eq:aosd_dist}).

\State \textbf{Admit} accepted raw $x$ within $\mathcal{P}_{90}$ of the nearest source prototype into $\mathcal{B}_{c^\star}$.
\end{algorithmic}
\end{algorithm}

\section{Experiments}
\label{sec:exp}

\subsection{Benchmark and Metrics}
\label{sec:ops}

\noindent\textbf{Benchmark.}
COSDA-HR~\cite{kishida2021object} contains $10$ episodes with a handheld-to-home domain shift. Source images are handheld captures of objects shown to a Toyota HSR robot~\cite{toyota2020helper} while slowly rotating, against a uniform background. Target images are captured by the robot's RGB-D camera during autonomous room exploration, with variable lighting, viewpoint, and clutter. The benchmark introduces $160$ instance classes across $16$ super-categories incrementally, $16$ classes per episode. The super-categories are everyday household objects, including cup, glass bottle, plastic bottle, book, dish, scissors, and socks, which span a wide range of difficulty for a frozen recognizer.

To our knowledge, COSDA-HR is the only public benchmark that jointly requires continual class arrival, open-set rejection, and cross-domain adaptation within a single evaluation protocol. To test generality beyond this single benchmark, we construct a second protocol on CORe50 (supp.\ Sec.~B) that imposes the same three constraints.

\begin{table}[b]\centering\small
\caption{\textbf{Metric names used in this paper and their COSDA-HR equivalents.}
Kishida et al.'s original names are in the second column. H-Score is
episode-averaged; BWT is terminal; KN\_Acc and KN\_Acc@90\%UNK are
final-episode.}
\label{tab:metrics}
\resizebox{\columnwidth}{!}{%
\begin{tabular}{lll}
\toprule
Our name & Kishida name & What it measures \\
\midrule
KN\_Acc          & top-1$(t{=}0.0)$ & known top-1, rejector off \\
KN\_Acc@90\%UNK  & top-1$(t{=}0.9)$ & known top-1 at $\ge90\%$ unknown recall \\
UNK\_Acc         & ---              & fraction of unknowns correctly rejected \\
H-Score          & ---              & harmonic mean of KN\_Acc and UNK\_Acc \\
BWT & ---            & terminal backward transfer \\
\bottomrule
\end{tabular}%
}
\end{table}

\begin{table*}[t]\centering
\caption{\textbf{On equal DINOv2-B features, ANCHOR leads on H-Score and the
strict open-set operating point while keeping terminal backward transfer
non-negative.}
Comparison on COSDA-HR ($10$ episodes), grouped by adaptation mechanism; metric
definitions and aggregation in \cref{tab:metrics}. $\dagger$: published number
from Kishida et al.; \textit{UDA Cumulative} trains jointly on all $160$ classes
(oracle). A dash marks an unavailable metric. Shaded rows are ours.}

\label{tab:comparison}
\resizebox{\textwidth}{!}{%
\begin{tabular}{llccccc}
\toprule
Method & Backbone & KN\_Acc~$\uparrow$ & KN\_Acc@90\%UNK~$\uparrow$ & H-Score~$\uparrow$ & AUROC~$\uparrow$ & BWT~$\uparrow$ \\
\midrule
\multicolumn{7}{@{}l}{\textit{Gradient-trained COSDA baselines (ResNet-18)}} \\
\midrule
Rehearsal$+$UDA$^\dagger$                        & ResNet-18 & $32.75$ & $16.71$ & ---     & ---     & ---      \\
BiC$+$UDA$^\dagger$~\cite{wu2019large}           & ResNet-18 & $32.39$ & $17.27$ & ---     & ---     & ---      \\
UDA Cumulative (oracle)$^\dagger$                & ResNet-18 & $34.38$ & $15.89$ & ---     & ---     & ---      \\
BiC$+$UDA (our repro.)\footnotemark[1]           & ResNet-18 & $23.60$ & $11.33$ & $27.03$ & $0.591$ & $-21.47$ \\
\midrule
\multicolumn{7}{@{}l}{\textit{Test-time adaptation (DINOv2-B)}} \\
\midrule
TENT~\cite{wang2020tent}                       & DINOv2-B & $50.17$     & $36.50$    & $8.44$ & $0.840$ & $-7.44$  \\
EATA~\cite{niu2022efficient}                   & DINOv2-B & $43.02$     & $28.57$    & $7.01$ & $0.829$ & $-7.72$  \\
T3A~\cite{iwasawa2021test}                     & DINOv2-B & $47.65$     & $39.46$    & $51.22$ & $\mathbf{0.859}$ & $-7.13$ \\
SHOT-IM~\cite{liang2020shot}                   & DINOv2-B & $58.77$ & $34.87$  & $53.41$ & $0.732$ & $-4.22$  \\
OVANet~\cite{saito2021ovanetonevsallnetworkuniversal} & DINOv2-B & $52.45$ & $7.35$ & $8.74$ & $0.509$ & $-4.82$  \\
\midrule
\multicolumn{7}{@{}l}{\textit{Training-free continual / frozen features (DINOv2-B)}} \\
\midrule
NCM $+$ Mahalanobis OSD~\cite{mensink2013ncm}     & DINOv2-B & $39.82$ & $27.86$ & $43.47$ & $0.818$ & $-5.63$  \\
FeCAM~\cite{goswami2023fecam}                     & DINOv2-B & $54.39$ & $36.60$ & $45.47$ & $0.824$ & $-7.35$  \\
RanPAC~\cite{mcdonnell2023ranpac}                 & DINOv2-B & $44.32$ & $29.88$ & $40.01$ & $0.835$ & $-10.03$  \\
\midrule
\multicolumn{7}{@{}l}{\textit{Source-free / open-set DA}} \\
\midrule
UOS-SFDA~\cite{litrico2026uncertainty} & DINOv2-B    & $45.23$ & $32.84$ & $49.86$ & $0.804$ & $-9.54$ \\
OpenXpert~\cite{li2025vlmopenxpert}    & SigLIP-B/16 & $38.49$ & $23.09$ & $43.76$ & $0.689$ & $-4.86$ \\
\midrule
\multicolumn{7}{@{}l}{\textbf{ANCHOR (Ours) : full pipeline with DAC $+$ AOSD}} \\
\midrule
\rowcolor{oursgray}\LSP{} Head (training-free)   & ResNet-18   & $39.17$ & $24.47$ & $46.23$ & $0.711$ & $\mathbf{+6.56}$  \\
\rowcolor{oursgray}\LSP{} Head (training-free)   & DINOv2-B    & $57.47$ & $41.93$ & $61.96$ & $0.821$ & $+6.27$ \\
\rowcolor{oursgray}\LSP{} Head (training-free)   & DINOv3-B/16 & $61.98$ & $41.42$ & $62.98$ & $0.825$ & $+2.71$ \\
\midrule
\rowcolor{oursgray}HAMR Head (source-trained)    & ResNet-18   & $39.55$ & $24.50$ & $46.69$ & $0.714$ & $+4.17$ \\
\rowcolor{oursgray}HAMR Head (source-trained)    & DINOv2-B    & $63.78$ & $44.98$ & $63.58$ & $0.821$ & $+4.58$ \\
\rowcolor{oursgray}HAMR Head (source-trained)    & DINOv3-B/16 & $\mathbf{67.90}$ & $\mathbf{45.39}$ & $\mathbf{64.57}$ & $0.825$ & $+2.78$ \\
\bottomrule
\end{tabular}%
}
\end{table*}

\vspace{5pt}
\noindent\textbf{Metrics.} We evaluate with four metrics; \cref{tab:metrics} maps our names to Kishida et al.'s notation. Our primary metric is \textbf{H-Score}, the harmonic mean of known-class accuracy (KN\_Acc) and unknown accuracy (UNK\_Acc) at the native threshold. Its harmonic-mean form penalizes any system that sacrifices either classification or rejection, so it cannot be improved by tuning one at the expense of the other. \textbf{KN\_Acc} is known-class top-1 with the rejector off, and \textbf{UNK\_Acc} is the fraction of unknown objects correctly rejected. \textbf{KN\_Acc@90\%UNK} is known-class top-1 at the strict threshold where unknown recall is at least $90\%$ (Kishida et al.'s headline operating point). \textbf{BWT} is backward transfer with the rejector active, evaluated at the terminal episode $T$ following the standard continual-learning definition~\cite{lopez2017gradient}; positive values indicate earlier classes are better recognized at the end of the stream than when first learned, negative values indicate forgetting. We report BWT at the open-set operating point because that is the configuration a deployed robot actually runs: it must reject unknowns while recognizing knowns, so the forgetting that matters is measured with the rejector on.

\subsection{Comparison with Prior Work}
\label{sec:comparison}

\footnotetext[1]{Our reproduction reaches $23.60$ KN\_Acc against the published $32.39$, running the official code with the published hyperparameters unchanged; we report this strictly matched replication rather than a re-tuned baseline. Full protocol, per-seed variance, and the same treatment for the TTA baselines are in supp.\ Sec.~C.}

\begin{figure*}
    \centering
    \includegraphics[width=\linewidth]{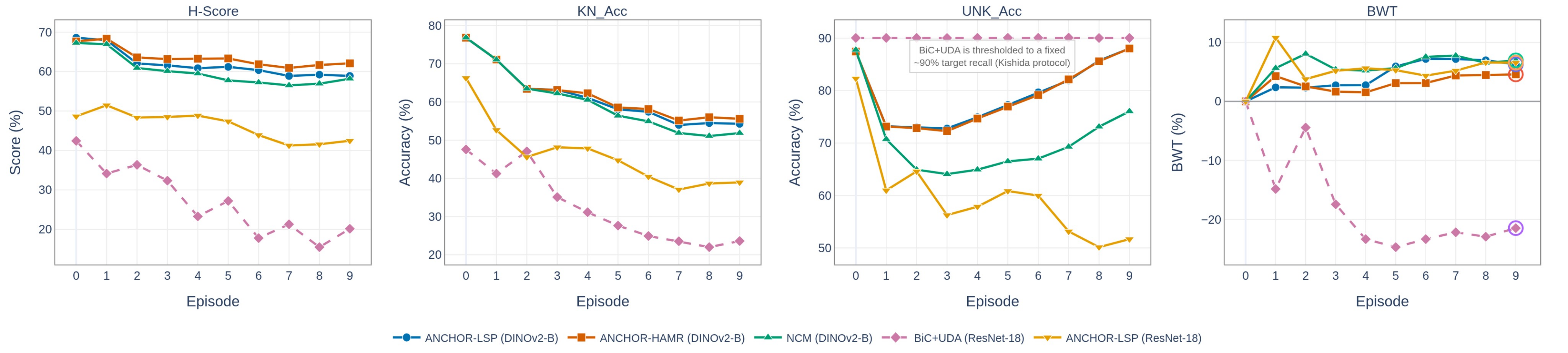}
    \caption{\textbf{Per-episode behavior on COSDA-HR} across the ten episodes:
    H-Score, known-class accuracy (KN\_Acc), unknown rejection (UNK\_Acc), and
    backward transfer (BWT). The two ANCHOR heads and the nearest-class-mean
    (NCM) baseline share identical frozen DINOv2-B features; ANCHOR-\LSP{} is
    also shown on ResNet-18, alongside BiC$+$UDA on its original ResNet-18
    backbone, included to compare trajectories rather than absolute values.
    BiC$+$UDA pins UNK\_Acc at its fixed $90\%$-recall operating point at the
    cost of very low known accuracy, leaving its H-Score at the bottom, while
    NCM, on the same features as ANCHOR, decays on both as classes accumulate.
    The BWT panel is the stability result: every ANCHOR configuration stays
    positive throughout and ends higher than it started.}
    \label{fig:episode_curve}
    \vspace{-5pt}
\end{figure*}

\Cref{tab:comparison} reports the comparison. Three controls isolate ANCHOR's architectural contributions. First, the performance gain is not derived solely from the stronger backbone. Frozen-feature baselines using the same DINOv2-B features (SHOT-IM, OVANet, and NCM$+$Mahalanobis) all yield negative backward transfer and lower overall H-Scores. SHOT-IM, for instance, reaches $57.62$ closed-set accuracy but drops to $34.87$ KN\_Acc@90\%UNK at the strict operating point, showing that standard parametric adaptation degrades under the open-set constraint. Second, the fundamental bottleneck lies in the domain shift rather than the incremental schedule. The oracle UDA Cumulative baseline, which trains jointly on all $160$ classes, reaches only $15.89$ KN\_Acc@90\%UNK. Third, ANCHOR remains effective on weaker backbones. With ResNet-18, the framework achieves up to $24.50$ KN\_Acc@90\%UNK with non-negative backward transfer, outperforming existing published gradient-trained baselines.

The architecture also transfers across foundation models unchanged: a drop-in upgrade from DINOv2-B to DINOv3-B/16 lifts both heads (to $62.98$ and $64.57$ H-Score) while backward transfer stays positive. Separability alone does not explain the result. ANCHOR's AUROC ($\approx0.82$) is matched or exceeded by several frozen-feature baselines (T3A $0.859$, RanPAC $0.835$, TENT $0.840$), yet all of them forget: T3A pairs the highest AUROC in the table with BWT $-7.13$. What ANCHOR adds is a threshold that converts separability into a stable operating point, which is what keeps forgetting low.

\subsection{Ablation Study}
\label{sec:ablation}

\begin{table}[h]\centering\small
\caption{\textbf{DAC and AOSD compose, and the reported pipeline additionally
applies Otsu calibration.} Component ablation on COSDA-HR (DINOv2-B). Each
block fixes one head, so rows within a block are directly comparable. The final
row of each block, shaded, adds label-free Otsu calibration (\cref{sec:aosd})
on top of DAC$+$AOSD.
\textbf{Bold} marks the best value per column within a block.}

\label{tab:ablation}
\resizebox{\columnwidth}{!}{%
\begin{tabular}{lccc}
\toprule
Configuration & KN\_Acc~$\uparrow$ & H-Score~$\uparrow$ & BWT~$\uparrow$ \\
\midrule
\multicolumn{4}{l}{\textit{\LSP{} head (training-free)}} \\
base                                        & $49.57$ & $58.22$ & $-0.17$ \\
\quad $+$ DAC                               & $57.80$ & $\mathbf{62.35}$ & $5.77$ \\
\quad $+$ AOSD                              & $49.57$ & $57.88$ & $0.33$ \\
\rowcolor{oursgray}\quad $+$ DAC $+$ AOSD   & $57.47$ & $61.96$ & $\mathbf{6.27}$ \\
\midrule
\multicolumn{4}{l}{\textit{HAMR head (source labels only)}} \\
base                                        & $56.04$ & $60.87$ & $0.50$ \\
\quad $+$ DAC                               & $63.67$ & $\mathbf{63.92}$ & $3.04$ \\
\quad $+$ AOSD                              & $56.04$ & $60.59$ & $1.17$ \\
\rowcolor{oursgray}\quad $+$ DAC $+$ AOSD   & $\mathbf{63.78}$ & $63.58$ & $\mathbf{4.58}$ \\
\midrule
\multicolumn{4}{l}{\textit{Negative control}} \\
Coupled-space OSD (align rejector) & \multicolumn{3}{c}{unknown acc.\ $-30$ percentage points} \\
\bottomrule
\end{tabular}%
}
\end{table}

We read \cref{tab:ablation} one question at a time (\LSP{} block).
\noindent\textbf{Does alignment help classification?} Yes: DAC alone
raises H-Score from $58.22$ to $62.35$ and KN\_Acc from $49.57$ to $57.80$.
\noindent\textbf{Does alignment alone fix forgetting?} On this benchmark no further fix is needed: DAC alone already turns backward transfer strongly positive ($-0.17\to+5.77$), since better-aligned classification features also make the admission gate and the rejector more reliable, even before AOSD's drift-scaled threshold is applied.
\noindent\textbf{Does the adaptive boundary alone suffice?} No: AOSD alone
leaves H-Score essentially unchanged ($58.22\to57.88$) and adds only a small further backward-transfer gain ($-0.17\to+0.33$), consistent with its role as a threshold correction rather than a classification improvement.
\noindent\textbf{Do alignment and boundary adaptation combine well?} Yes: combined, and before any threshold calibration, DAC$+$AOSD reaches the best joint operating point ($H{=}62.89$, BWT $+9.58$), confirming the two components are complementary rather than redundant. Layering Otsu calibration (\cref{sec:aosd}) on top gives the full pipeline we report: it trades a few points of H-Score and BWT for a markedly stricter rejection boundary, landing at $H{=}61.96$, BWT $+6.27$. The HAMR block shows the same shape at a higher ceiling (HAMR alone $60.87/{+0.50}$, $+$DAC $63.92/{+3.04}$, $+$AOSD $60.59/{+1.17}$, $+$DAC$+$AOSD $64.55/{+7.25}$, full pipeline $63.58/{+4.58}$), since the linear head sharpens fine-grained discrimination while the rejection gate stays independent of it.

The negative control is the design ANCHOR deliberately avoids. If the rejector scores in the aligned space instead of the raw space, the alignment transform pulls unknown features into the known manifold, and open-set (unknown) accuracy drops by more than $30$ percentage points ($82.53\%\to50.53\%$ for \LSP{}, $82.30\%\to51.42\%$ for HAMR). This is the more obvious single-space design, and naming it explicitly makes clear what the decoupling yields.

\subsection{Analysis}
\label{sec:analysis}

\noindent\textbf{Per-episode dynamics.}
\Cref{fig:episode_curve} traces all four metrics across episodes against two
reference points. NCM (cosine to the source mean, the $p{=}0$ case of \LSP{};
H${=}56.21$) uses the same frozen features as ANCHOR and isolates the effect of
the subspace, prototype update, and adaptive boundary: on identical features it
loses ground as the task grows, whereas both ANCHOR heads stay flat in H-Score.
BiC$+$UDA, the gradient-trained prior method, holds its rejection at the fixed
$90\%$-recall operating point but collapses in known accuracy, so its H-Score
sits at the bottom, the forgetting that the negative backward transfer in
\cref{tab:comparison} summarizes. We compare trajectories here rather than
absolute values, since BiC$+$UDA runs on a different backbone.

\noindent\textbf{Where the method applies (backbones).}
\Cref{tab:comparison} and the backbone study in supp.\ Sec.~H place ANCHOR on several backbones spanning four pretraining families. Two patterns are worth stating plainly, because they bound where the method applies. First, masked-image-modeling backbones (ViT-MAE~\cite{he2022mae}, Swin-SimMIM ~\cite{xie2022simmim}) reach near-random H-Score; their features capture local texture but do not form the semantically coherent hyperspherical clusters that a cosine boundary needs. Second, vision-language backbones (CLIP~\cite{ilharco2021openclip}, SigLIP~\cite{zhai2023siglip}) classify reasonably but give strongly negative backward transfer. Their features are pre-aligned to text embeddings, so inter-class geometry is governed by language structure rather than visual compactness. Our source-calibrated $\tau_{\mathrm{base}}$, which assumes the cosine-distance distribution reflects visual class tightness, therefore systematically over-rejects drifted known features and produces negative backward transfer. This indicates that the decoupling principle requires a backbone whose hyperspherical structure is shaped by visual self-supervision rather than by language alignment. We additionally tested whether text supervision helps more directly, by anchoring class prototypes to CLIP/SigLIP text embeddings instead of visual means; it makes both benchmarks worse, for a diagnosed mechanistic reason (supp.\ Sec.~H.1).

\noindent\textbf{Super-category analysis.}
\label{sec:supercat} Gains are not uniform across Kishida et al.'s super-categories~\cite{kishida2021object}: they concentrate where the gradient baseline failed worst, on deformable or texture-uniform objects such as scissors, dishes, and plastic bottles, where a single mean prototype is a poor summary and the baseline rejects almost everything. ANCHOR recovers usable recognition there while sharply cutting false-rejection, and merely matches the baseline on already-distinctive rigid objects. The two heads divide along the same line: HAMR's trained angular margins help most on confusable deformable classes, while LSP's training-free subspace suffices on the distinctive ones. Full per-category breakdown in supp.\ Sec.~I.

\noindent\textbf{Generalization: CORe50.} We construct a CORe50~\cite{lomonaco2017core50} continual open-set protocol under the same three constraints (supp.\ Sec.~B). On DINOv2-B, ANCHOR reaches the highest accuracy at the strict operating point
($67.56$) and the highest H-Score ($72.57$), and is the only method with positive backward transfer. Raw KN\_Acc is not comparable across rows here, because the baselines' rejectors admit nearly everything at the native threshold: OVANet's $87.53$ falls to $48.50$ once $90\%$ of unknowns must be rejected, and its H-Score
and backward transfer are the weakest in the table, whereas ANCHOR's per-class boundary is already active and its value is unchanged at $64.96$. SHOT-IM sustains a moderate H-Score but still forgets. The result does not hold uniformly across backbones: on several, including ResNet-18, ANCHOR improves known-class accuracy
while backward transfer turns negative (supp.\ Sec.~H). This follows the backbone-family pattern of \cref{sec:analysis}, since our source-calibrated geometry depends on hyperspherical structure that not every pretraining scheme provides.

\begin{table}[h]
\centering
\caption{\textbf{CORe50 (Severe Shift: $s9$)}, DINOv2-B backbone.\\ Mahalanobis is the H-Score-tuned setting.}
\label{tab:core50}
\renewcommand{\arraystretch}{1.15}
\resizebox{\columnwidth}{!}{%
\begin{tabular}{lcccc}
\toprule
Method & KN\_Acc~$\uparrow$ & \makecell[c]{KN\_Acc@\\[0.3ex]90\%UNK~$\uparrow$} & H-Score~$\uparrow$ & BWT~$\uparrow$ \\
\midrule
OVANet~\cite{saito2021ovanetonevsallnetworkuniversal} & $87.53$ & $48.50$ & $24.52$ & $-17.36$ \\
SHOT-IM~\cite{liang2020shot}                          & $86.07$ & $0.37$  & $50.58$ & $-2.27$ \\
Mahalanobis~\cite{mensink2013ncm}                     & $82.23$ & $55.68$ & $66.13$ & $-9.99$  \\
\rowcolor{oursgray}ANCHOR-\LSP{} (Ours)               & $64.96$ & $64.96$ & $71.99$ & $1.30$  \\
\rowcolor{oursgray}ANCHOR-HAMR (Ours)                 & $67.56$ & ${\textbf{67.56}}$ & ${\textbf{72.57}}$ & $\textbf{2.09}$ \\
\bottomrule
\end{tabular}%
}
\vspace{-10pt}
\end{table}

\section{Conclusion}
\label{sec:conclusion}

The takeaway is a principle, not a system: under joint domain shift and open-set rejection, classification and rejection belong in separate feature spaces, because the alignment that helps the classifier pulls unknowns across the rejection boundary. ANCHOR shows this decoupling is sufficient on its own: operating on a frozen backbone and adapting only prototype geometry in closed form raises known-class accuracy while maintaining strictly non-negative backward transfer—requiring only one matrix square root per episode and zero target-stream backpropagation. Adaptation becomes an inference-time operation, not on-device training. We expect it to transfer to other methods on well-structured feature spaces.

\noindent\textbf{Limitations \& Future Work.} ANCHOR requires backbones forming semantically coherent hyperspherical clusters; masked-image models (e.g., ViT-MAE) optimize local patches and lack this global cohesion. Furthermore, vision-language models (e.g., CLIP) act as closed-set matchers. Contrastive alignment restricts features to an anisotropic cone, artificially compressing margins between fine-grained subclasses. While CORe50's clean environmental shifts are easily absorbed, COSDA-HR's severe blur and cropping induce massive geometric drift that collapses these compressed boundaries. Finally, DAC utilizes transductive target covariance. Streaming estimation on small rolling windows is mathematically under-determined, which slightly degrades H-Score and backward transfer (supp.\ \S F), leaving purely causal alignment as future work.

\bibliographystyle{ieee_fullname}
\bibliography{references}

\end{document}